%% file: AnonymousSubmission2027.tex
\documentclass[letterpaper]{article} 
\usepackage[preprint]{aaai2027}  
\usepackage[hyphens]{url}  
\usepackage{graphicx} 
\usepackage{natbib}  
\usepackage{caption} 
\usepackage{algorithm}
\usepackage{algorithmic}

\usepackage{newfloat}
\usepackage{listings}
\DeclareCaptionStyle{ruled}{labelfont=normalfont,labelsep=colon,strut=off} 
\floatstyle{ruled}
\newfloat{listing}{tb}{lst}{}
\floatname{listing}{Listing}

\usepackage{booktabs}
\usepackage{amsmath}   
\usepackage{amssymb}
\usepackage{multirow} 

\title{Survey-to-Text Representation Learning for Cross-Instrument Predictive
  Modelling with Bootstrap-Regularised Uncertainty Quantification}

\author {
    Sara Matijevic\textsuperscript{\rm 1},
    Christopher Yau\textsuperscript{\rm 1}\corresponding
}
\affiliations {
    \textsuperscript{\rm 1}Women's and Reproductive Health Department, Unviersity of Oxford \\
    christopher.yau@wrh.ox.ac.uk
}

\begin{document}

\maketitle

\begin{abstract}
Survey instruments measuring the same underlying construct are often incompatible as they differ in their questions, response scales and scoring systems. As a result, predictive models trained on one instrument cannot be applied to another, and cohorts measured with different questionnaires cannot be pooled for model development. We propose a semantic harmonisation framework that converts structured survey responses into natural-language narratives using a large language model, embeds them into a shared semantic space, and trains predictive models on the resulting representations. Because narrative generation is stochastic, we explicitly model this variability through a variance-regularised objective and an extension based on embedding perturbations. Across two health surveys and two language-model backends, pooling data across incompatible instruments consistently improved discrimination (AUC 0.762 vs. 0.723), while substantially reducing narrative-induced prediction variability (change in predicted risk across alternative narratives: 2.6 vs. 4.4 percentage points). In a real deployment setting based on the temporary withdrawal of the SF-12 questionnaire during the COVID-19 pandemic, the pooled model maintained substantially more stable predictions than a model trained on a single instrument. These results demonstrate that semantic harmonisation enables predictive modelling across incompatible survey instruments without requiring shared questionnaire items or respondents.
\end{abstract}


\section{Introduction}


Surveys are structured instruments designed to collect information about individuals through predefined questions. These are administered at scale throughout population health research, health services evaluation and the social sciences to measure constructs that cannot be observed directly. Well-known examples include the PHQ-9 \citep{kroenke2001phq9} and GAD-7 \citep{spitzer2006gad7}, which are used routinely in primary care to assess depression and anxiety. Long-running panel studies administer such instruments to tens of thousands of respondents at repeated intervals \citep{sonnega2014hrs}. The resulting data are extensively reused for secondary analysis and, increasingly, as the input to predictive models.


Although many instruments target the same domain, they do not necessarily agree on how to measure it. Two questionnaires may differ in the items they contain, in the response scales they use, and in the way their responses are scored \citep{fried2017overlap,fried2015sumscores}. Therefore a predicted model fitted to one instrument cannot accept responses from another, and two cohorts measured with different questionnaires cannot be combined into a single training set. 


Surveys can change within a single study over time in response to respondent burden, cost, mode of administration and shifting policy priorities. For example, the UK Household Longitudinal Study \citep{buck2012understandingsociety} responded to the COVID pandemic by adding a shortened COVID-19 Study of nine waves between April 2020 and September 2021. These waves only retained some parts of the survey before reverting to normal in 2023 \citep{ukhls}. A model trained on the SF-12 responses collected before the pandemic therefore had no admissible input for the duration of the pandemic.


In survey-based studies, comparability across different questionnaires is often achieved through psychometric linking. Item Response Theory (IRT) models infer an individual's value on an unobserved latent trait (e.g., psychological distress) from their responses to multiple questionnaire items \citep{samejima1969graded}. Because the latent trait is defined independently of any particular questionnaire, different instruments designed to measure the same construct can be jointly calibrated onto a common metric, making scores comparable across questionnaires \citep{kolen2014testequating}. Although psychometric linking is well established and widely used to harmonise patient-reported outcome measures \citep{choi2014prosetta}, it requires a separate IRT model to be fitted for each survey, and the instruments must be connected through shared items or respondents who completed both surveys.

\begin{figure}[!t]
    \centering
    \includegraphics[width=0.48\textwidth]{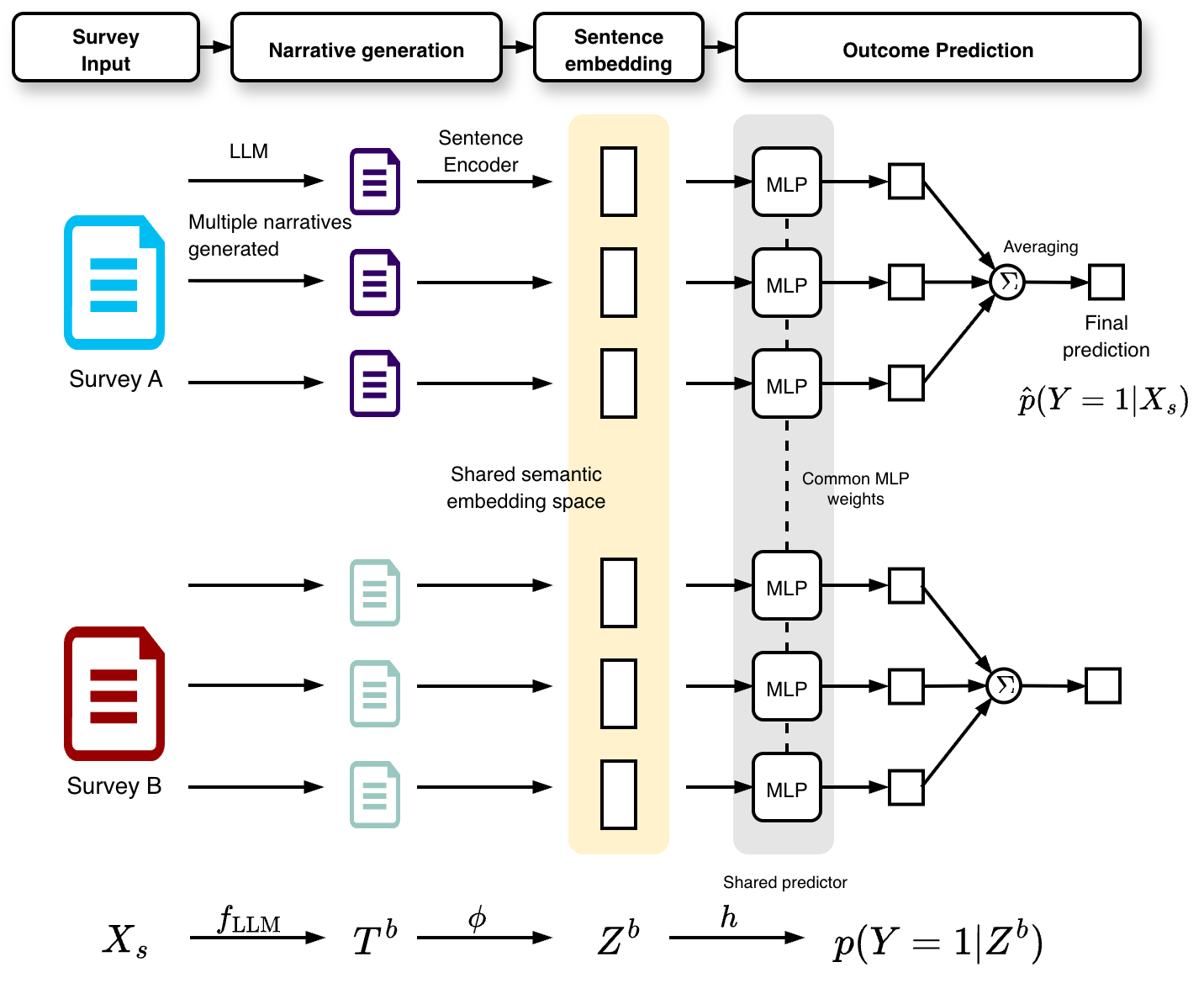}
    \caption{Schematic Overview of Proposed Model.}
    \label{fig:overview}
\end{figure}

We propose a different approach that harmonises instruments semantically rather than at the level of variables (Figure \ref{fig:overview}). Each respondent's responses are converted into a natural language narrative by a large language model (LLM). The narratives are embedded by a sentence encoder, and prediction is carried out in the resulting embedding space, which is common to all instruments by construction. Textual representations have previously been used to unify electronic health records with incompatible coding systems \citep{hur2022descemb,grasp2026}; what distinguishes our setting is that survey incompatibility is psychometric rather than lexical. Because the LLM mapping from responses to text is stochastic, we explicitly account for this source of variability during model training following the individual-level bootstrapping regularisation method proposed by \citet{matijevic2026bootstrap}. 

This framework enables a single model to be trained across instruments that share neither items nor respondents, a setting in which psychometric linking cannot be applied at all, while recovering the prediction stability that the stochastic narrative creation step would otherwise cost. The framework requires only that the instruments can be described in the same language, and applies to any differentiable binary outcome model. We evaluate it on two health surveys, under two large language models, and across a real withdrawal of an instrument from an ongoing panel study.

\section{Related work}


Beyond conventional psychometric linking, more flexible measurement models have been proposed to relax some of its assumptions. For example, \citet{irtharmonization2014} jointly calibrate a multidimensional bi-factor IRT model across two instruments, allowing multiple latent traits rather than assuming that all items measure a single construct. A related line of work, integrative data analysis, jointly analyses individual-level responses from multiple studies using moderated nonlinear factor analysis (MNLFA) \citep{curran2014mnlfa}. However, both approaches require some connection between instruments, either through shared respondents or shared questionnaire items.


A separate line of work addresses incompatible structured data by representing it as text. DescEmb \citep{hur2022descemb} embeds the textual descriptions of medical codes rather than the codes themselves, showing that models can be trained on pooled records from hospitals using different coding systems. Similarly, GRASP \citep{grasp2026} projects medical codes into a shared semantic space using a language model, enabling risk models to transfer across countries and coding systems without harmonisation to a common data model, although it focuses on transferring models between cohorts rather than jointly training on pooled data. Both rely on each code being associated with a standardised textual description, which serves as the input to the embedding model.

Serialising tabular rows into sentences for consumption by language models is by now well studied \citep{hegselmann2023tabllm,dinh2022lift,tabgemma2025}. Feature spaces that are entirely disjoint have also been addressed, though by a different route: LATTLE \citep{lattle2025} transplants attention weights from a pretrained language model into a tabular architecture rather than converting rows to text, and transfers from a source domain to a target domain on which it is then evaluated. Additionally, the training objective we adopt belongs to the family of consistency regularisers, which penalise the variance of predictions across augmented views of an input \citep{xie2020uda,liang2021rdrop}. 
 
Existing approaches therefore leave an important gap. Psychometric methods require overlap between instruments and reduce responses to low-dimensional latent traits, while methods for incompatible structured data rely on semantic descriptions that survey items do not possess. Transfer learning methods, in contrast, adapt models across cohorts rather than learning jointly from pooled data. As a result, none directly addresses learning from cohorts measured with disjoint survey instruments.

\section{Method}
\label{sec:method}

\subsection{Overview}


Let $X_s$ denote a vector of raw survey responses and let $Y \in \{0, 1\}$ denote a binary outcome. We seek to learn a binary prediction model $g$ such that:
\begin{equation}
    p(Y = 1|X_s) = g(X_s).
\end{equation}
Instead of modelling $g$ directly, we decompose it as:
\begin{align}
    T &= f_{\mathrm{LLM}}(X_s),\\
    Z &= \phi(T),\\
    p(Y=1|Z) &= h(Z),
\end{align}
where $T$ denotes a stochastic narrative generated by a pre-trained, fixed LLM conditioned on $X_s$, $Z$ is an embedding produced by a pre-trained and fixed sentence encoding model $\phi$ and $h$ is a learnable multi-layer perceptron (MLP) model which maps the embedding $Z$ to the predicted probability of the outcome. 


\subsection{The proposed model}
\label{sec:proposed}

To account for the stochastic nature of narrative generation, we adopt the following training objective for $h$:
\begin{equation}
  \mathcal{L}
  =
  \mathbb{E}_{T}\!\left[
  \ell\!\left(h(Z),Y\right)
  \right]
  +
  \lambda
  \operatorname{Var}_T\!\left(
  h(Z)
  \right).
  \label{eq:loss1}
\end{equation}
where the expectation is taken over the stochastic narratives generated by the LLM. The first term is the expected binary cross-entropy loss, while the second penalises variability in predictions across alternative narratives of the same respondent \cite{matijevic2026bootstrap}. The parameter $\lambda$ controls the strength of this regularisation.

In practice, we approximate the expectations required by sampling $B$ narratives:
\begin{align}
  T^{(b)} &= f^{(b)}_{\mathrm{LLM}}(X_s), \qquad b = 1,\dots, B, \\
  Z^{(b)} &= \phi\!\left(T^{(b)}\right).
\end{align}

Final predictions are obtained by averaging across the sampled narratives:
\begin{equation}
  \hat{p}(Y=1|Z)
  =
  \frac{1}{B}\sum_{b=1}^{B} h\!\left(Z^{(b)}\right),
  \label{eq:pred1}
\end{equation}



\subsection{An extension: embedding perturbation}
\label{sec:extension}

The formulation above accounts for variability introduced by narrative generation. To improve robustness we extend the model to account for the sensitivity of the predictive model to small displacements in the embedding space. We therefore consider an extension in which each embedding is additionally perturbed with Gaussian noise:
\begin{equation}
  Z^{(b,c)} = Z^{(b)} + \epsilon^{(c)}, \qquad
  \epsilon^{(c)} \sim \mathcal{N}(0, \Sigma), \quad c = 1,\dots,C ,
  \label{eq:perturb}
\end{equation}
Predictions are averaged across both sources of variability,
\begin{equation}
  \hat{p}(Y=1|Z)
  =
  \frac{1}{BC}
  \sum_{b=1}^{B}
  \sum_{c=1}^{C}
  h\!\left(Z^{(b,c)}\right),
  \label{eq:pred}
\end{equation}
and training minimises
\begin{equation}
  \mathcal{L}
  =
  \mathbb{E}_{T,\epsilon} \!\left[
  \ell\!\left(h(Z),Y\right)
  \right]
  +
  \lambda
  \operatorname{Var}_{T,\epsilon}\!\left(
  h(Z)
  \right).
  \label{eq:loss2}
\end{equation}
We refer to this model as the proposed model \emph{with representation sampling}.

\subsection{Uncertainty decomposition}

The stochastic narrative generation and embedding perturbation introduced above permit the predictive variance to be decomposed into two interpretable components: a semantic component arising from narrative generation and a representation component arising from perturbations in the embedding space. The semantic component is defined as
\begin{equation}
U_{\mathrm{semantic}}
=
\operatorname{Var}_b\!\left(
\mathbb{E}_c\!\left[
h(Z^{(b,c)})
\right]
\right),
\label{eq:usem}
\end{equation}
while the representation component is
\begin{equation}
U_{\mathrm{representation}}
=
\mathbb{E}_b\!\left[
\operatorname{Var}_c\!\left(
h(Z^{(b,c)})
\right)
\right].
\label{eq:urepr}
\end{equation}
By the law of total variance, the total predictive uncertainty is
$
U_{\mathrm{total}}
=
U_{\mathrm{semantic}}
+
U_{\mathrm{representation}}.
$

\subsection{Baseline models}

We compare the proposed framework against three baselines to isolate the contribution of semantic representations and stochastic augmentation. Together, the baselines progressively introduce (i) the survey-to-text transformation and (ii) stochastic narrative generation, allowing the contribution of each component to be evaluated independently.

\paragraph{Baseline 1 (Structured survey model).}

A predictive model is trained directly on the structured survey responses,
\[
    Y = g(X_s).
\]

\paragraph{Baseline 2 (Single narrative embedding).}

Each structured response vector is converted into a \emph{single} sampled narrative,
\[
    T = f_{\mathrm{LLM}}(X_s), \qquad
    Z = \phi(T),
\]
and a predictive model is trained on the resulting embeddings,
\[
    Y = h(Z).
\]

\paragraph{Baseline 3 (Multi-narrative augmentation).}

For each structured input, multiple textual realisations are generated and embedded, producing $\{(Z^{(b)},Y)\}_{b=1}^{B}$.
Each embedding is treated as an independent training instance, effectively flattening the replicated representations from $(N,B,D)$ to $(NB, D)$ (where $D$ is the embedding dimensionality) so that the per-respondent grouping is not preserved. The predictive model is trained on these replicated embeddings without the variance regularisation or embedding perturbation introduced in the proposed method. At inference, predictions are obtained by averaging across sampled narratives.

Baseline~1 has no pooled analogue because the two instruments contain different numbers of items and therefore do not share a common feature space. Appendix~C reports two structured alternatives that perform pooling by other means.

\section{Experimental Setup}

\subsection{Datasets}

For the study, we used 2 distinct UK surveys, each comprised of 2 parts. 

\paragraph{Understanding Society.}

Understanding Society, the UK Household Longitudinal Study \citep{buck2012understandingsociety,ukhls}, administers both the twelve-item Short Form Health Survey (SF-12) \citep{ware1996sf12} and the twelve-item General Health Questionnaire (GHQ-12) \citep{goldberg1997ghq} within the same annual wave. The two instruments share no items. The SF-12 records general health and functioning over a four-week recall window, whereas the GHQ-12 records psychological distress relative to the respondent's usual state, and the two are scored by different conventions.

We take the outcome to be a binary indicator of whether a respondent has ever reported an emotional, nervous or psychiatric problem, recorded in a separate health-conditions module and therefore derived from neither instrument. Of the 30{,}581 respondents completing both instruments in the 2019 wave, 13{,}190 have the outcome recorded, and 4{,}616 of these fall within the subsample for which narratives were generated; these form the analysis set, with an outcome prevalence of 6.4\%. Respondents with the outcome recorded are similar to those without on age (55.1 versus 55.4 years), sex (58.3\% versus 57.6\% female) and mean GHQ score (1.54 versus 1.59), suggesting that the recording pattern is not strongly informative.

\paragraph{NHS Community Mental Health Survey.}

The NHS Community Mental Health Survey 2023 \citep{cmhsurvey} provides a second setting with the same structure. We treat two disjoint item blocks as separate instruments: Care Quality (Q8--Q18, 10 items) and Treatment and Crisis (Q19--Q30, 15 items). The outcome is an overall experience rating of at least 7 out of 10 (Q38), recorded separately from both blocks. The analysis set comprises $N = 5{,}000$ respondents, with an outcome prevalence of 61.8\%.

\paragraph{Simulating separately measured cohorts.}

Both surveys administer both instruments to the same respondents. To simulate two cohorts measured with different questionnaires, rather than a single cohort augmented with additional items, respondents are randomly partitioned into two equally sized groups. Group $X$ contributes only instrument A's narratives and group $Y$ only instrument B's, so that no respondent appears with both. Four training regimes follow: \textbf{A-only}, trained on group $X$ alone;
\textbf{B-only}, trained on group $Y$ alone; \textbf{Pooled}, trained on $X \cup Y$ and therefore on twice the data; and \textbf{Pooled$_n$}, trained on a random subsample of $X \cup Y$ matched in size to a single-instrument training set. Pooled$_n$ is the control that separates the contribution of
instrument diversity from that of data volume. For further details, see Appendix~E.

\subsection{Implementation}

\paragraph{Narrative generation.}

Each respondent's ordinal responses are first rendered as an itemised summary containing the question stem and selected response label for each item, preceded by age and sex where available. The resulting summary is then passed to the language model with an instruction to produce a concise clinical narrative of two to three sentences while varying the phrasing naturally. No outcome information appears in the prompt at any point. Full prompt and example generations are given in Appendix~A.

We generate $B = 5$ realisations per respondent with sampling temperature 1.0 and a limit of 200 completion tokens, leaving all other decoding parameters at their provider defaults. A strictly positive temperature is required for the method to be defined: under greedy decoding the $B$ narratives would be identical and $U_{\mathrm{semantic}}$ would vanish by construction. We verify for each backend that repeated queries on the same input produce distinct narratives.

The entire pipeline is run under two language model backends: \texttt{gpt-5.4-nano}, a proprietary model accessed through a commercial API, and \texttt{google/gemma-4-31B-it}, an open-weights instruction-tuned model of 31 billion parameters. The two differ in scale, training data and licensing, so agreement between them provides evidence that the principal findings are robust to the choice of narrative generator.

\paragraph{Embedding.}

Narratives are embedded with \texttt{all-MiniLM-L6-v2} \citep{reimers2019sbert}, a sentence transformer producing 384-dimensional representations with mean pooling and $L_2$ normalisation. The encoder is used without domain adaptation and its weights are frozen throughout, so the embedding space is fixed and identical for every instrument and every model we compare.

\begin{table*}[t]
  \centering
  \small
  \setlength{\tabcolsep}{1mm}
  \begin{tabular}{@{}llcccccccc@{}}
  \toprule
   &  & \multicolumn{4}{c}{GPT-5.4-nano} & \multicolumn{4}{c}{Gemma 4 31B} \\
  \cmidrule(lr){3-6}\cmidrule(lr){7-10}
   &  & A-only & B-only & Pooled & Pooled$_n$ & A-only & B-only & Pooled & Pooled$_n$ \\
  \midrule
  \multicolumn{10}{l}{\emph{Understanding Society}} \\
  \multirow{4}{*}{AUC}
   & B2                       & 0.662\,\textsubscript{.036} & 0.669\,\textsubscript{.038} & 0.732\,\textsubscript{.030} & 0.719\,\textsubscript{.031} & 0.716\,\textsubscript{.032} &
  0.715\,\textsubscript{.029} & 0.746\,\textsubscript{.026} & 0.736\,\textsubscript{.028} \\
   & B3                       & 0.698\,\textsubscript{.033} & 0.709\,\textsubscript{.036} & 0.756\,\textsubscript{.030} & 0.745\,\textsubscript{.028} & 0.660\,\textsubscript{.047} &
  0.710\,\textsubscript{.029} & 0.758\,\textsubscript{.028} & 0.749\,\textsubscript{.027} \\
   & Proposed                 & \textbf{0.704}\,\textsubscript{.032} & \textbf{0.723}\,\textsubscript{.030} & \textbf{0.762}\,\textsubscript{.027} & \textbf{0.749}\,\textsubscript{.028} &
  \textbf{0.731}\,\textsubscript{.028} & \textbf{0.733}\,\textsubscript{.026} & \textbf{0.764}\,\textsubscript{.025} & \textbf{0.753}\,\textsubscript{.026} \\
   & \quad + repr.\ sampling  & 0.693\,\textsubscript{.033} & 0.714\,\textsubscript{.030} & 0.753\,\textsubscript{.027} & 0.743\,\textsubscript{.028} & 0.726\,\textsubscript{.027} &
  0.730\,\textsubscript{.027} & 0.757\,\textsubscript{.026} & 0.748\,\textsubscript{.028} \\
  \cmidrule(l){2-10}
  \multirow{4}{*}{ECE}
   & B2                       & 0.036\,\textsubscript{.020} & 0.065\,\textsubscript{.031} & 0.016\,\textsubscript{.009} & \textbf{0.014}\,\textsubscript{.006} & \textbf{0.024}\,\textsubscript{.010} &
  0.018\,\textsubscript{.009} & 0.016\,\textsubscript{.008} & 0.014\,\textsubscript{.007} \\
   & B3                       & 0.064\,\textsubscript{.039} & 0.026\,\textsubscript{.012} & 0.017\,\textsubscript{.010} & 0.017\,\textsubscript{.009} & 0.086\,\textsubscript{.040} &
  0.031\,\textsubscript{.024} & 0.020\,\textsubscript{.009} & 0.019\,\textsubscript{.007} \\
   & Proposed                 & 0.039\,\textsubscript{.014} & \textbf{0.024}\,\textsubscript{.011} & \textbf{0.014}\,\textsubscript{.008} & 0.015\,\textsubscript{.007} & 0.024\,\textsubscript{.011} &
  \textbf{0.017}\,\textsubscript{.008} & \textbf{0.014}\,\textsubscript{.007} & \textbf{0.013}\,\textsubscript{.007} \\
   & \quad + repr.\ sampling  & \textbf{0.033}\,\textsubscript{.013} & 0.029\,\textsubscript{.012} & 0.019\,\textsubscript{.009} & 0.016\,\textsubscript{.007} & 0.025\,\textsubscript{.009} &
  0.021\,\textsubscript{.008} & 0.016\,\textsubscript{.008} & 0.015\,\textsubscript{.006} \\
  \midrule
  \multicolumn{10}{l}{\emph{NHS Community Mental Health Survey}} \\
  \multirow{4}{*}{AUC}
   & B2                       & 0.784\,\textsubscript{.017} & 0.804\,\textsubscript{.023} & 0.840\,\textsubscript{.011} & 0.832\,\textsubscript{.011} & 0.836\,\textsubscript{.015} &
  0.848\,\textsubscript{.013} & 0.860\,\textsubscript{.011} & 0.856\,\textsubscript{.011} \\
   & B3                       & 0.801\,\textsubscript{.018} & 0.835\,\textsubscript{.027} & \textbf{0.869}\,\textsubscript{.011} & \textbf{0.864}\,\textsubscript{.011} & 0.839\,\textsubscript{.015} &
  0.849\,\textsubscript{.018} & 0.874\,\textsubscript{.011} & 0.870\,\textsubscript{.009} \\
   & Proposed                 & 0.807\,\textsubscript{.013} & \textbf{0.838}\,\textsubscript{.018} & 0.862\,\textsubscript{.011} & 0.855\,\textsubscript{.012} & 0.854\,\textsubscript{.011} &
  \textbf{0.867}\,\textsubscript{.012} & \textbf{0.876}\,\textsubscript{.011} & \textbf{0.872}\,\textsubscript{.011} \\
   & \quad + repr.\ sampling  & \textbf{0.811}\,\textsubscript{.012} & 0.821\,\textsubscript{.015} & 0.842\,\textsubscript{.014} & 0.835\,\textsubscript{.012} & \textbf{0.857}\,\textsubscript{.010} &
  0.867\,\textsubscript{.011} & 0.871\,\textsubscript{.011} & 0.869\,\textsubscript{.010} \\
  \cmidrule(l){2-10}
  \multirow{4}{*}{ECE}
   & B2                       & 0.147\,\textsubscript{.040} & \textbf{0.078}\,\textsubscript{.033} & 0.051\,\textsubscript{.021} & 0.048\,\textsubscript{.017} & 0.089\,\textsubscript{.036} &
  \textbf{0.044}\,\textsubscript{.013} & 0.047\,\textsubscript{.013} & 0.046\,\textsubscript{.015} \\
   & B3                       & 0.134\,\textsubscript{.049} & 0.081\,\textsubscript{.030} & \textbf{0.040}\,\textsubscript{.013} & \textbf{0.042}\,\textsubscript{.014} & 0.089\,\textsubscript{.046} &
  0.074\,\textsubscript{.036} & \textbf{0.039}\,\textsubscript{.012} & \textbf{0.038}\,\textsubscript{.015} \\
   & Proposed                 & 0.126\,\textsubscript{.043} & 0.081\,\textsubscript{.025} & 0.048\,\textsubscript{.014} & 0.049\,\textsubscript{.015} & 0.067\,\textsubscript{.031} &
  0.053\,\textsubscript{.019} & 0.040\,\textsubscript{.013} & 0.038\,\textsubscript{.013} \\
   & \quad + repr.\ sampling  & \textbf{0.082}\,\textsubscript{.029} & 0.111\,\textsubscript{.016} & 0.068\,\textsubscript{.015} & 0.064\,\textsubscript{.014} & \textbf{0.054}\,\textsubscript{.020} &
  0.063\,\textsubscript{.013} & 0.046\,\textsubscript{.010} & 0.047\,\textsubscript{.010} \\
  \bottomrule
  \end{tabular}
  \caption{Discrimination and calibration on the mixed test population, 40
  partitions. Subscripts give the standard deviation across partitions.
  Instrument A is the SF-12 for Understanding Society and the Care Quality block
  for the CMH survey; instrument B is the GHQ-12 and the Treatment and Crisis
  block respectively.} 
  \label{tab:main}
\end{table*}

\paragraph{Predictive model.}

All models are multilayer perceptrons with hidden layers of width 64 and 32, ReLU activations and a sigmoid output, trained with Adam at a learning rate of $10^{-3}$ for 30 epochs with a batch size of 64 under binary cross-entropy loss. For the narrative-based models the input is the 384-dimensional embedding, giving $384 \rightarrow 64 \rightarrow 32 \rightarrow 1$. Baseline~1 uses the same hidden-layer architecture, with the input layer adjusted to the dimensionality of the standardised raw ordinal items: 12 for both Understanding Society instruments and 10 or 15 for the two CMH blocks. We used a regularisation penalty parameter $\lambda = 0.1$ for all experiments and $C = 3$ for the representation sampling model variant. Computing infrastructure, software versions and seeding are described in Appendix~F.

\subsection{Evaluation}

All narrative-based models are evaluated on the same mixed test population, containing respondents described by either instrument, so that a model must serve both cohorts rather than only the one it was trained on. Baseline~1 is the exception, as a model fitted to one instrument's raw items has no admissible input for a respondent described by the other, so it cannot be scored on the mixed population under any training regime. Its performance is reported separately, on each instrument's own respondents, in Appendix~D.

We report discrimination as the area under the receiver operating characteristic curve (AUC) and calibration as the expected calibration error (ECE), computed by partitioning predicted probabilities into ten equal-width bins and averaging the absolute difference between mean prediction and observed frequency within each bin, weighted by bin occupancy. We additionally report $\operatorname{Var}_b(h(Z^{(b)}))$, the variance of a respondent's prediction across the $B$ narrative realisations, as a measure of how far a prediction moves with the description rather than with the respondent. This is computed separately for each test respondent, then averaged over the test population and over partitions, so a tabulated value is the mean per-respondent variance. For the deployment analysis we report $U_{\mathrm{total}}$ relative to its value at the 2019 baseline. For this, we additionally use a longitudinal cohort observed at all eleven time points, disjoint from the training sample.

Results are averaged over 40 partitions. Each partition independently redraws both randomisations: respondents are assigned at random to the two equally sized instrument groups, and each group is then split 80/20 into training and test sets. On Understanding Society this yields 1{,}846 training and 462 test respondents per group, and a mixed test population of 924; on the CMH survey it yields 2{,}000 and 500 per group, and a mixed test population of 1{,}000. Paired Wilcoxon signed-rank tests are computed across partitions.

\section{Results}


\begin{table}[t]
  \centering
  \small
  \setlength{\tabcolsep}{1mm}
  \begin{tabular}{@{}llcccc@{}}
  \toprule
  Dataset & Model & A-only & B-only & Pooled & Pooled$_n$ \\
  \midrule
  \multirow{3}{*}{\parbox{1.8cm}{Understanding\\Society\\(GPT-5.4)}}
  & B3               & 5.10 & 1.54 & 1.80 & 1.90 \\
  & Proposed         & 1.21 & 0.70 & 0.76 & 0.70 \\
  & + repr.\ samp.   & \textbf{0.51} & \textbf{0.42} & \textbf{0.31} & \textbf{0.30} \\
  \midrule
  \multirow{3}{*}{\parbox{1.8cm}{Understanding\\Society\\(Gemma 4)}}
  & B3               & 7.38 & 2.71 & 1.66 & 1.92 \\
  & Proposed         & 0.77 & 0.52 & 0.60 & 0.59 \\
  & + repr.\ samp.   & \textbf{0.39} & \textbf{0.34} & \textbf{0.27} & \textbf{0.30} \\
  \midrule
  \multirow{3}{*}{\parbox{1.8cm}{NHS CMH\\(GPT-5.4)}}
  & B3               & 17.28 & 13.19 & 11.69 & 12.73 \\
  & Proposed         & 14.16 & 9.52 & 10.37 & 10.35 \\
  & + repr.\ samp.   & \textbf{9.77} & \textbf{4.09} & \textbf{5.51} & \textbf{5.63} \\
  \midrule
  \multirow{3}{*}{\parbox{1.8cm}{NHS CMH\\(Gemma 4)}}
  & B3               & 13.05 & 12.37 & 10.08 & 11.67 \\
  & Proposed         & 8.86 & 8.15 & 6.90 & 7.53 \\
  & + repr.\ samp.   & \textbf{6.83} & \textbf{5.78} & \textbf{5.17} & \textbf{5.59} \\
  \bottomrule
  \end{tabular}
  \caption{Variance of a respondent's prediction across the $B$ narrative
  realisations ($\times 10^{-3}$), averaged over the mixed test population and 40
  partitions. Lower is better.}
  \label{tab:stability}
\end{table}

\subsection{Pooling across instruments}

Pooling narratives across disjoint survey instruments consistently improves prediction on the mixed test population. As shown in Table~\ref{tab:main}, the pooled configuration achieves higher AUC than either single-instrument configuration across both datasets, both language-model backends and all narrative-based models. This result holds despite the paired instruments sharing no questionnaire items, indicating that their narratives can be mapped into a sufficiently coherent shared representation space for joint predictive modelling. 

Across the pooled configurations, the proposed model achieves the highest AUC in three of the four settings, with Baseline~3 performing slightly better in the remaining setting (0.869 versus 0.862 on the CMH survey under GPT-5.4-nano). Relative to the better single-instrument configuration, the proposed model increases AUC by $+0.039$ and $+0.031$ on Understanding Society under GPT-5.4-nano and Gemma~4~31B, respectively. On the CMH survey, the corresponding gains are $+0.024$ and $+0.009$. All four improvements are significant at $p<10^{-6}$. 

The size-matched Pooled$_n$ condition retains a substantial proportion of the full pooling benefit, preserving approximately 56--71\% of the AUC improvement across the four settings. Instrument diversity therefore contributes substantially beyond the effect of increased sample size, although the consistently stronger performance of full pooling indicates an additional benefit from data volume. 

Calibration generally improves under pooling as well. For the proposed model, ECE on Understanding Society under GPT-5.4-nano decreases from 0.024 in the better calibrated single-instrument configuration to 0.014 under pooling. On the CMH survey, it decreases from 0.081 to 0.048. Similar reductions are observed under Gemma, although the magnitude of the improvement varies across datasets and models.

\subsection{Prediction stability}

Because narratives are generated stochastically, the same respondent may give rise to several semantically equivalent but linguistically different descriptions. We therefore evaluate prediction stability as the variance of a respondent's predicted risk across the B generated narratives averaged over respondents and partitions (Table~\ref{tab:stability}). Lower values indicate greater stability.

The proposed model consistently reduces narrative induced prediction variance relative to Baseline 3 across both datasets, both language model backends and all training regimes (all $p \leq 1.3 \times 10^{-11}$). On Understanding Society, reductions range from a factor of 2.2 to 9.6, while on the CMH survey they range from 1.1 to 1.5. In the size-matched pooled Understanding Society setting, this corresponds to a reduction in the root mean square variation of individual predicted risks from 4.4 to 2.6 percentage points.

Embedding perturbation reduces prediction variance further in every configuration (all $p < 10^{-11}$), but at the cost of a modest decrease in discrimination (AUC reductions of 0.004-0.009 in three settings and 0.021 in the remaining setting). These results reveal a clear stability-accuracy trade-off: increasing robustness to alternative narrative descriptions improves prediction stability but can slightly reduce discriminative performance.

\subsection{Deployment across an instrument withdrawal}
\label{sec:deployment}

The previous experiments evaluate semantic harmonisation by partitioning a single population into groups defined by the survey instrument. The withdrawal of the SF-12 from Understanding Society study provides a complementary deployment setting in which the change of instrument occurred in practice and was external to the modelling procedure. Models are trained on non-cohort respondents from 2019 and evaluated at all eleven time points on a longitudinal cohort disjoint from the training sample. At each wave, respondents are scored using the instrument they would actually have received: the SF-12 in 2019 and 2023, and the GHQ-12 throughout the nine intervening waves in which the SF-12 was unavailable.

Following the prediction stability analysis, we evaluate the size-matched pooled model with representation sampling, which achieved the lowest narrative-induced prediction variance in the previous section. The size-matched design ensures that any advantage over the SF-12-only model cannot be attributed simply to a larger training sample.

\begin{figure}[t]
\centering
\includegraphics[width=\columnwidth]{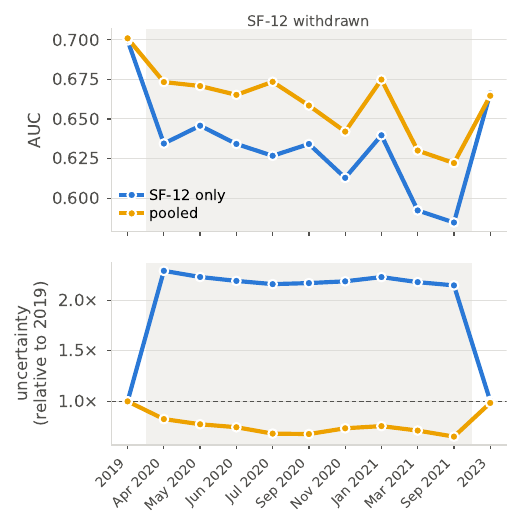}
\caption{Deployment across the SF-12 withdrawal window (shaded).}
\label{fig:covid}
\end{figure}

Figure~\ref{fig:covid} shows the full timeline. Averaged over the withdrawal window, the SF-12-only model loses 0.077 AUC relative to its 2019 baseline, while its total predictive uncertainty rises to $2.20\times$ its baseline
level. By comparison, the pooled model loses 0.044 AUC and maintains uncertainty at $0.73\times$ its 2019 level. The pattern replicates under Gemma~4~31B, where the corresponding AUC changes are $-0.066$ and $-0.050$, although the increase in uncertainty for the SF-12-only model is smaller ($1.19\times$).

Both models experience some loss in discrimination across the pandemic period, reflecting temporal drift in the underlying population. Despite this simultaneous temporal shift and instrument withdrawal, the pooled model maintains consistently low predictive uncertainty throughout the deployment
period. In contrast, uncertainty for the SF-12-only model more than doubles while the SF-12 is unavailable before returning to its 2019 level when the instrument is reinstated.

\subsection{Hyperparameter sensitivity analysis}

The proposed model has two fixed hyperparameters: the variance penalty $\lambda$ and the number of narrative realisations $B$. We vary each around the reference configuration used throughout the paper ($\lambda = 0.1$, $B = 5$), while holding all other settings fixed. Results are computed on the same 40 partitions and mixed test population. All models in this section use the training objective without embedding perturbation.

\begin{figure*}[t]
    \centering
    \includegraphics[width=0.9\textwidth]{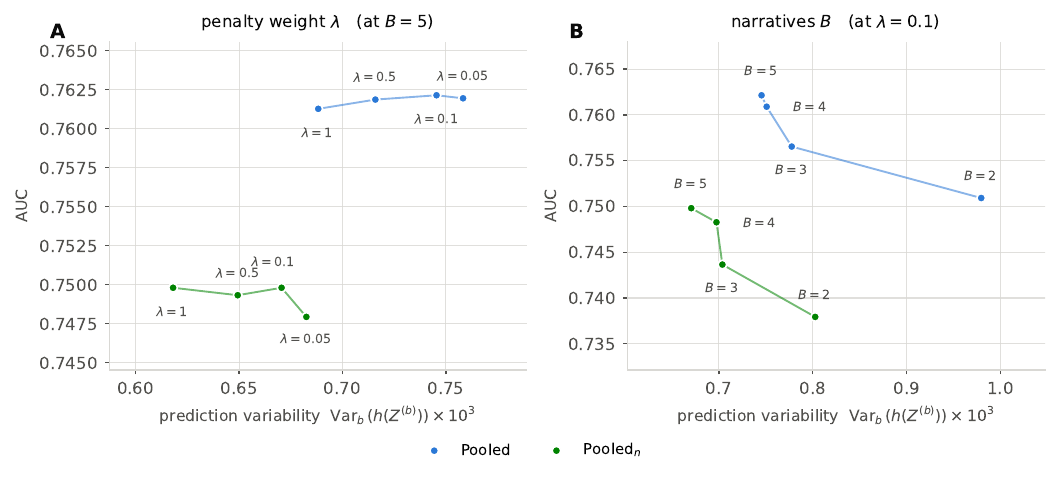}
    \caption{\textbf{Hyperparameter sensitivity.} Prediction variability against discrimination as (\textbf{A}) the penalty weight $\lambda$ and (\textbf{B}) the number of narratives $B$ are varied, on Understanding Society under the GPT-5.4-nano backend, averaged over the same 40 partitions used throughout.}
\label{fig:sweep}
\end{figure*}

Figure~\ref{fig:sweep} summarises the resulting trade-off between discrimination and prediction variability. Increasing $\lambda$ consistently reduces prediction variability with only a modest reduction in discrimination. Increasing the number of narratives improves both discrimination and prediction stability, although the gains diminish beyond $B=4$. The reference configuration therefore provides a good compromise between predictive performance, stability and computational cost.

\section{Discussion}

This work addresses a setting that is common in longitudinal studies and data integration but largely absent from the machine learning literature: learning predictive models from cohorts measured with incompatible survey instruments. Rather than attempting to reconcile questionnaire items directly, we show that natural-language narratives provide a shared semantic representation in which models can be trained jointly despite the instruments sharing neither items nor respondents. Across two surveys and two language-model backends, pooling consistently improved predictive performance over single-instrument models, while explicitly modelling narrative variability substantially increased prediction stability. The deployment experiment further demonstrated that these benefits extend beyond controlled experimental partitions to a real change in data collection, where the pooled model remained substantially more stable during the temporary withdrawal of the SF-12 questionnaire.

Our results suggest that semantic harmonisation provides a practical alternative when conventional psychometric linking cannot be applied. Existing approaches typically require shared questionnaire items or respondents to estimate a common latent scale. In contrast, the proposed framework requires only that responses can be expressed in the same natural language. This substantially broadens the range of settings in which heterogeneous survey data may be analysed jointly, including retrospective integration of independently collected cohorts and longitudinal studies whose measurement instruments evolve over time.

An important observation is that the stochasticity introduced by language models cannot be ignored. Treating multiple generated narratives as independent training examples improved discrimination but resulted in substantially greater variation in individual predictions. Explicitly regularising this variation consistently reduced prediction instability, while the representation-sampling extension reduced it further at the cost of a modest decrease in discrimination. These findings suggest that prediction stability should be considered alongside conventional metrics such as AUC when language models are incorporated into predictive pipelines.

Several limitations should be acknowledged. First, both evaluation datasets contain responses to both instruments, allowing incompatible cohorts to be simulated through random partitioning. Although this enables controlled comparison while preserving a common outcome, truly independent cohorts may differ systematically in demographics, case mix or data quality. Second, the framework assumes that different questionnaires measure sufficiently similar underlying constructs for their responses to admit a common semantic representation. It is not intended to harmonise instruments targeting fundamentally different concepts. Finally, only binary prediction tasks were considered; extending the framework to survival analysis, regression and multitask learning represents a natural direction for future work.

More broadly, this work illustrates how language models can be used to construct common representations for otherwise incompatible structured data. Longitudinal cohort studies have improved our understanding of health, ageing and society, providing evidence that has shaped clinical practice. Methods that maintain compatibility across changes in data collection may help ensure that future predictive models can continue to benefit from the full historical depth of these valuable datasets.

\bigskip

\clearpage
\appendix
\input{appendix}

\bibliography{aaai2027}

\end{document}

%% file: appendix.tex




\section{A\quad Prompt and example generations}
\paragraph{Generation prompt.} Each respondent's ordinal responses are first rendered as an itemised summary, with one line per item, giving the question stem and the selected response label, preceded by age and sex where available. That summary is then passed to the LLM with the instruction: \emph{``Convert the following structured health survey responses into a concise, natural clinical narrative in 2--3 sentences. Vary the phrasing naturally.''} No outcome information appears in the prompt at any point.

  \paragraph{Example.} Two of the five realisations generated for one Understanding Society respondent from the SF-12:

  \begin{quote}\small
  \emph{(1)} A 42-year-old woman reports very good general health with no limitations in moderate physical activities or climbing several flights of stairs, though physical health affected her productivity some of the time. She
  also notes intermittent emotional effects, including occasionally feeling downhearted and having problems that interfere slightly with social activities and sometimes work quality. Overall, pain did not interfere with her normal work, and she feels full of life, calm, and peaceful at times.

  \emph{(2)} The 42-year-old woman reports very good general health with no limitations in moderate physical activities or climbing several flights of stairs. She notes that physical health has interfered with her desired work and
  daily activities ``some of the time,'' and emotional concerns have done so as well, including occasionally making her less careful than usual; however, bodily pain does not interfere with her normal work. Over the past four weeks, she has felt full of life and calm only some of the time, and she has experienced feeling downhearted or depressed a little of the time, with only mild interference in
  social activities.
  \end{quote}

\section{B\quad Variable definitions and data files}

  The sample derivation, outcome definitions and partitioning scheme are given in
  the Experimental Setup. This appendix records the variable-level detail required
  to reproduce the extraction from the deposited files.

  \paragraph{Understanding Society.} Data are drawn from UK Data Service SN 8644 for the 2019 wave and the
  COVID-19 Study waves, and SN 9471 for the 2023 main
  survey. Variable names carry a wave prefix, so the 2019 file exposes the SF-12
  item \texttt{scsf1} as \texttt{jk\_scsf1}; base names are otherwise consistent
  across waves.

  The twelve SF-12 items are \texttt{scsf1}, \texttt{scsf2a}, \texttt{scsf2b},
  \texttt{scsf3a}, \texttt{scsf3b}, \texttt{scsf4a}, \texttt{scsf4b},
  \texttt{scsf5}, \texttt{scsf6a}, \texttt{scsf6b}, \texttt{scsf6c} and
  \texttt{scsf7}. The twelve GHQ-12 items are \texttt{scghqa} through
  \texttt{scghql}. The outcome is \texttt{hcondever22}, recorded in the
  health-conditions module; responses coded negative denote missingness and are
  excluded. The GHQ caseness score \texttt{scghq2\_dv}, which is a deterministic
  function of the GHQ-12 items and therefore unsuitable as an outcome here, is not
  used.

\paragraph{COVID-19 Study waves.} The nine waves are identified by the prefixes
  \texttt{ca} (April 2020), \texttt{cb} (May 2020), \texttt{cc} (June 2020),
  \texttt{cd} (July 2020), \texttt{ce} (September 2020), \texttt{cf} (November
  2020), \texttt{cg} (January 2021), \texttt{ch} (March 2021) and \texttt{ci}
  (September 2021). Each administers the GHQ-12 but not the SF-12. Together with
  the 2019 wave and the 2023 main survey these form the eleven time points of the
  deployment analysis. The deployment cohort is disjoint from the training sample;
  the absence of overlap is asserted programmatically at run time rather than
  assumed.

\paragraph{NHS Community Mental Health Survey.} Data are drawn from UK Data Service SN 9289. Instrument A is the Care Quality block, questions Q8--Q18 (10 items); instrument B is the Treatment and Crisis block, questions Q19--Q30 (15 items). The outcome is derived from Q38, an overall experience rating on a 0--10 scale, dichotomised at 7.

\section{C\quad Structured pooling alternatives}

A dense model on raw questionnaire items has no natural pooled representation because the instruments contain different questions. Two structured alternatives nevertheless allow pooling without using text representations. The `Proposed' row reproduces the proposed model from Table~1 of the main paper (GPT-5.4-nano) for comparison. \textbf{GBM-missing} stacks both instruments into a single wide feature matrix, with each respondent having one instrument observed and the other represented as missing values. A gradient-boosted model is then trained using native missing-value handling, without imputation. \textbf{SumScore} standardises each instrument's total score within instrument and pools the resulting standardised scores. Both baselines use the same 40 partitions and training regimes.

\begin{center}
\small
\begin{tabular}{llcccc}
\toprule
Dataset & Method & A-only & B-only & Pooled & Pooled$_n$ \\
\midrule
Und.\ Society & GBM-missing & 0.618 & 0.610 & 0.716 & 0.690 \\
              & SumScore    & 0.485 & 0.516 & 0.511 & 0.522 \\
              & Proposed    & 0.704 & 0.723 & \textbf{0.762} & \textbf{0.749} \\
\midrule
NHS CMH       & GBM-missing & 0.695 & 0.679 & \textbf{0.871} & \textbf{0.859} \\
              & SumScore    & 0.653 & 0.653 & 0.653 & 0.653 \\
              & Proposed    & 0.807 & 0.838 & 0.862 & 0.855 \\
\bottomrule
\end{tabular}
\end{center}

SumScore cannot benefit from pooling because its predictor is fixed before any model is trained: a respondent's standardised total depends only on their own answers, so the ordering of the test population is independent of the training subset. A classifier taking this single scalar as input can only apply a monotone transformation, and AUC depends only on the induced ordering. Training therefore cannot change the magnitude of discrimination; it determines only the sign of the fitted coefficient, which decides whether the reported value is $A$ or $1-A$.

On the CMH survey, higher standardised totals genuinely predict the outcome, every training subset recovers a positive coefficient, and all four regimes therefore achieve an identical AUC of 0.653. On Understanding Society, the total score is only weakly predictive, making the fitted coefficient unstable across partitions.

GBM-missing provides a substantially stronger structured baseline. On Understanding Society, the proposed method improves pooled performance by 0.046 AUC (0.762 versus 0.716). On the CMH survey, GBM-missing performs marginally better (0.871 versus 0.862). This suggests that when individual instruments already provide strong predictive signal, a structured model with instrument-specific decision rules can be competitive with semantic harmonisation.

However, the benefit of the proposed method is that it does not require a predefined feature schema. GBM-missing assumes that every instrument occupies designated columns in a fixed feature space, making it applicable only when all instruments are known during model development. In contrast, semantic harmonisation maps any questionnaire that can be rendered into text into the same shared embedding space, allowing models to remain applicable when instruments change or new questionnaires are introduced without redefining the feature representation or retraining the model.

\section{D\quad Within-instrument results}

The main text reports performance on the mixed test population, for which Baseline~1 is undefined because it operates directly on raw questionnaire items. Evaluating each model only on respondents from the instrument on which it was trained allows Baseline~1 to be included and answers a complementary question: whether converting structured responses into text sacrifices predictive information relative to modelling the original questionnaire items. Results are shown for Understanding Society using GPT-5.4-nano over the same 40 partitions. Unless otherwise stated, each model is trained only on the instrument named in the column heading.

\begin{center}
\small
\begin{tabular}{lcccc}
\toprule
 & \multicolumn{2}{c}{SF-12 respondents} & \multicolumn{2}{c}{GHQ-12 respondents} \\
\cmidrule(lr){2-3}\cmidrule(lr){4-5}
Model & AUC & ECE & AUC & ECE \\
\midrule
B1 (raw items)          & 0.762 & 0.024 & 0.726 & 0.023 \\
B2                      & 0.717 & \textbf{0.016} & 0.731 & 0.019 \\
B3                      & \textbf{0.763} & 0.021 & 0.746 & 0.023 \\
Proposed                & 0.757 & 0.021 & \textbf{0.748} & \textbf{0.017} \\
\quad + repr.\ sampling & 0.753 & 0.021 & 0.745 & 0.020 \\
\midrule
Proposed, Pooled        & \textbf{0.771} & 0.019 & \textbf{0.755} & 0.018 \\
Proposed, Pooled$_n$    & 0.757 & 0.020 & 0.745 & 0.019 \\
\bottomrule
\end{tabular}
\end{center}

Two observations emerge. First, verbalisation does not appear to sacrifice predictive information. Relative to Baseline~1, the proposed model is only 0.005 AUC lower on the SF-12 (0.757 versus 0.762) and 0.022 higher on the GHQ-12 (0.748 versus 0.726). On the SF-12, Baseline~1 and B3 achieve essentially identical discrimination (0.762 and 0.763), both marginally exceeding the proposed model.

Second, pooling does not trade instrument-specific performance for broader coverage. The pooled proposed model matches or improves upon every single-instrument model on its own respondents while remaining applicable across both instruments, achieving 0.771 versus 0.757 on the SF-12 and 0.755 versus 0.748 on the GHQ-12. Pooling therefore provides broader applicability without sacrificing within-instrument predictive performance.

\section{E \quad Simulation of separately measured cohorts}

\begin{figure}[!ht]
    \centering
    \includegraphics[width=\textwidth]{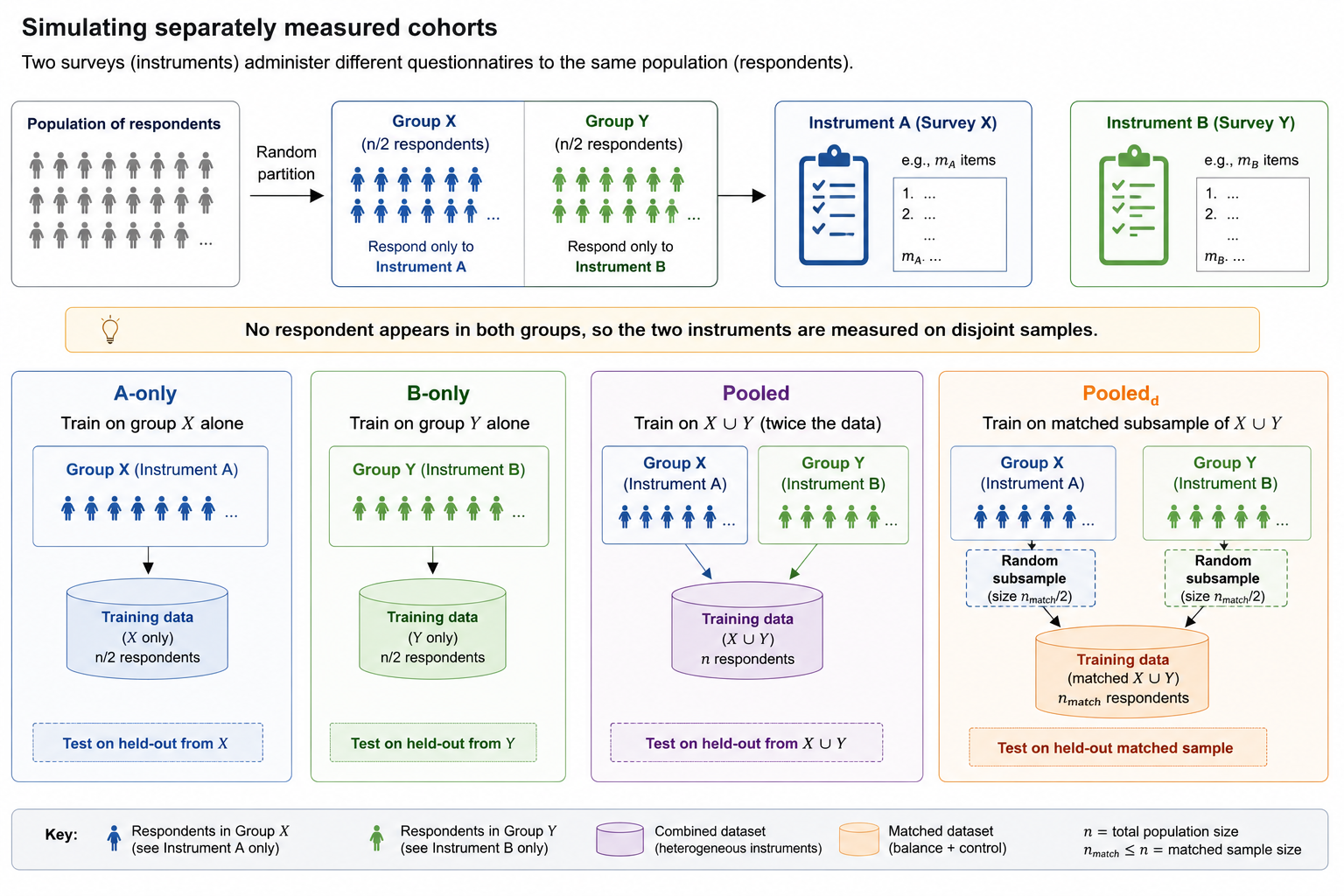}
    \caption{Simulation of separately measured cohorts.}
    \label{fig:methods}
\end{figure}

Both evaluation datasets administer both survey instruments to every respondent. To emulate the more challenging setting of independently collected cohorts measured with incompatible questionnaires, respondents are randomly partitioned into two equally sized groups. Group $X$ contributes responses from instrument $A$ only, while group $Y$ contributes responses from instrument $B$ only, ensuring that no respondent appears with both instruments. Figure~\ref{fig:methods} illustrates the resulting data partitioning and the four training regimes considered in the experiments.

The \textbf{A-only} and \textbf{B-only} models are trained using a single instrument only. The \textbf{Pooled} model combines respondents from both groups, doubling the available training data while preserving instrument incompatibility. Finally, \textbf{Pooled$_n$} trains on a random subsample of the pooled data matched in size to a single-instrument training set. Comparing Pooled with Pooled$_n$ distinguishes improvements due to increased sample size from those arising from learning across multiple survey instruments.

 \section{F\quad Computing infrastructure and reproducibility}

All experiments were run on a single Apple~M2 machine (8-core CPU, 16\,GB unified memory) under macOS~14.6.1, using Python~3.12.2 with PyTorch~2.3.0, scikit-learn~1.6.1, NumPy~1.26.4, pandas~2.2.2, SciPy~1.13.0 and sentence-transformers~2.7.0. Model fitting was performed on CPU; no GPU was used. A full 40-partition run of the main experiment takes approximately one hour per dataset and language-model backend. Narrative generation was carried out through a commercial API for GPT-5.4-nano and a hosted inference endpoint for Gemma~4~31B, so generation cost is not directly comparable between the two backends.

Each partition derives all of its randomness from a single seed offset given by the partition index, so the assignment of respondents to instrument groups, the train/test division and the subsampling used for the size-matched pooled configuration are all reproducible from that index alone. The learning rate, number of epochs, batch size and hidden-layer widths were fixed a priori and were not tuned; only $\lambda$ and $B$ were varied, as reported in the hyperparameter sensitivity analysis.


%% file: aaai2027.bib
@article{hur2022descemb,
  title={Unifying heterogeneous electronic health records systems via text-based code embedding},
  author={Hur, Kyunghoon and Lee, Jiyoung and Oh, Jungwoo and Price, Wesley and Kim, Young-Hak and Choi, Edward},
  journal={arXiv preprint arXiv:2111.09098},
  year={2021}
}

@article{grasp2026,
  title={Large language models improve transferability of electronic health record-based predictions across countries and coding systems},
  author={Kirchler, Matthias and Ferro, Matteo and Lorenzini, Veronica and van de Water, Robin P and FinnGen Ganna Andrea 3 and Lippert, Christoph and Ganna, Andrea},
  journal={npj Digital Medicine},
  year={2026},
  publisher={Nature Publishing Group UK London}
}

@article{lattle2025,
  title={LLM Attention Transplant for Transfer Learning of Tabular Data Across Disparate Domains},
  author={Kowsar, Ibna and Akhter, Kazi F and Samad, Manar D},
  journal={arXiv preprint arXiv:2511.06161},
  year={2025}
}

@article{hegselmann2023tabllm,
  title={Tabllm: Few-shot classification of tabular data with large language models},
  author={Hegselmann, Stefan and Buendia, Alejandro and Lang, Hunter and Agrawal, Monica and Jiang, Xiaoyi and Sontag, David},
  journal={arXiv preprint arXiv:2210.10723},
  year={2022}
}

@article{dinh2022lift,
  title={Lift: Language-interfaced fine-tuning for non-language machine learning tasks},
  author={Dinh, Tuan and Zeng, Yuchen and Zhang, Ruisu and Lin, Ziqian and Gira, Michael and Rajput, Shashank and Sohn, Jy-yong and Papailiopoulos, Dimitris and Lee, Kangwook},
  journal={Advances in Neural Information Processing Systems},
  volume={35},
  pages={11763--11784},
  year={2022}
}

@article{tabgemma2025,
  title={TabGemma: Text-Based Tabular ICL via LLM using Continued Pretraining and Retrieval},
  author={Schindler, G{\"u}nther and Schambach, Maximilian and Medek, Michael and Thelin, Sam},
  journal={arXiv preprint arXiv:2511.03570},
  year={2025}
}

@book{kolen2014testequating,
  title={Test equating: Methods and practices},
  author={Kolen, Michael J and Brennan, Robert L},
  year={2013},
  publisher={Springer Science \& Business Media}
}

@article{irtharmonization2014,
  title={Item response theory approaches to harmonization and research synthesis},
  author={Gibbons, Robert D and Perraillon, Marcelo Coca and Kim, Jong Bae},
  journal={Health Services and Outcomes Research Methodology},
  volume={14},
  number={4},
  pages={213--231},
  year={2014},
  publisher={Springer}
}

@article{samejima1969graded,
  title={Estimation of latent ability using a response pattern of graded scores},
  author={Samejima, Fumiko},
  journal={Psychometrika},
  volume={34},
  number={S1},
  pages={1--97},
  year={1969},
  publisher={Springer-Verlag}
}

@article{fried2015sumscores,
  title={Depression sum-scores don’t add up: why analyzing specific depression symptoms is essential},
  author={Fried, Eiko I and Nesse, Randolph M},
  journal={BMC medicine},
  volume={13},
  number={1},
  pages={72},
  year={2015},
  publisher={Springer}
}

@article{fried2017overlap,
  title={The 52 symptoms of major depression: Lack of content overlap among seven common depression scales},
  author={Fried, Eiko I},
  journal={Journal of affective disorders},
  volume={208},
  pages={191--197},
  year={2017},
  publisher={Elsevier}
}

@article{kroenke2001phq9,
  title={The PHQ-9: validity of a brief depression severity measure},
  author={Kroenke, Kurt and Spitzer, Robert L and Williams, Janet BW},
  journal={Journal of general internal medicine},
  volume={16},
  number={9},
  pages={606--613},
  year={2001},
  publisher={Wiley Online Library}
}

@article{spitzer2006gad7,
  title={A brief measure for assessing generalized anxiety disorder: the GAD-7},
  author={Spitzer, Robert L and Kroenke, Kurt and Williams, Janet BW and L{\"o}we, Bernd},
  journal={Archives of internal medicine},
  volume={166},
  number={10},
  pages={1092--1097},
  year={2006},
  publisher={American Medical Association}
}

@article{sonnega2014hrs,
  title={Cohort profile: the health and retirement study (HRS)},
  author={Sonnega, Amanda and Faul, Jessica D and Ofstedal, Mary Beth and Langa, Kenneth M and Phillips, John WR and Weir, David R},
  journal={International journal of epidemiology},
  volume={43},
  number={2},
  pages={576--585},
  year={2014},
  publisher={Oxford University Press}
}

@article{ware1996sf12,
  title={A 12-Item Short-Form Health Survey: construction of scales and preliminary tests of reliability and validity},
  author={Ware, John E and Kosinski, Mark and Keller, Susan D},
  journal={Medical care},
  volume={34},
  number={3},
  pages={220--233},
  year={1996},
  publisher={LWW}
}

@article{goldberg1997ghq,
  title={The validity of two versions of the GHQ in the WHO study of mental illness in general health care},
  author={Goldberg, David P and Gater, Richard and Sartorius, Norman and Ustun, T Bedirhan and Piccinelli, Marina and Gureje, Oye and Rutter, Cindy},
  journal={Psychological medicine},
  volume={27},
  number={1},
  pages={191--197},
  year={1997},
  publisher={Cambridge University Press}
}

@article{buck2012understandingsociety,
  title={Understanding Society: design overview},
  author={Buck, Nick and McFall, SL},
  journal={Longitudinal and life course studies},
  volume={3},
  number={1},
  pages={5--17},
  year={2012},
  publisher={The Society for Longitudinal and Life Course Studie}
}

@article{curran2014mnlfa,
  title={A moderated nonlinear factor model for the development of commensurate measures in integrative data analysis},
  author={Curran, Patrick J and McGinley, James S and Bauer, Daniel J and Hussong, Andrea M and Burns, Alison and Chassin, Laurie and Sher, Kenneth and Zucker, Robert},
  journal={Multivariate behavioral research},
  volume={49},
  number={3},
  pages={214--231},
  year={2014},
  publisher={Taylor \& Francis}
}

@article{choi2014prosetta,
  title={Establishing a common metric for depressive symptoms: linking the BDI-II, CES-D, and PHQ-9 to PROMIS depression.},
  author={Choi, Seung W and Schalet, Benjamin and Cook, Karon F and Cella, David},
  journal={Psychological assessment},
  volume={26},
  number={2},
  pages={513},
  year={2014},
  publisher={American Psychological Association}
}

@article{matijevic2026bootstrap,
  title={Bootstrapping-based Regularisation for Reducing Individual Prediction Instability in Clinical Risk Prediction Models},
  author={Matijevic, Sara and Yau, Christopher},
  journal={arXiv preprint arXiv:2602.11360},
  year={2026}
}

@article{xie2020uda,
  title={Unsupervised data augmentation for consistency training},
  author={Xie, Qizhe and Dai, Zihang and Hovy, Eduard and Luong, Thang and Le, Quoc},
  journal={Advances in neural information processing systems},
  volume={33},
  pages={6256--6268},
  year={2020}
}

@article{liang2021rdrop,
  title={R-drop: Regularized dropout for neural networks},
  author={Wu, Lijun and Li, Juntao and Wang, Yue and Meng, Qi and Qin, Tao and Chen, Wei and Zhang, Min and Liu, Tie-Yan and others},
  journal={Advances in neural information processing systems},
  volume={34},
  pages={10890--10905},
  year={2021}
}

@inproceedings{reimers2019sbert,
  author    = {Nils Reimers and Iryna Gurevych},
  title     = {Sentence-BERT: Sentence Embeddings using Siamese {BERT}-Networks},
  booktitle = {Proceedings of the 2019 Conference on Empirical Methods in Natural Language Processing and the 9th International Joint Conference on Natural Language Processing (EMNLP-IJCNLP)},
  pages      = {3982--3992},
  year       = {2019},
  publisher  = {Association for Computational Linguistics},
  doi        = {10.18653/v1/D19-1410}
}

@misc{ukhls,
    author = {University of Essex, Institute for Social and Economic Research},
    title = {Understanding Society: COVID-19 Study, 2020-2021},
    year = {2021},
    note = {11th Edition},
    howpublished = {DOI: http://doi.org/10.5255/UKDA-SN-8644-11}
    }

@misc{cmhsurvey,
  author       = {{Care Quality Commission}},
  title        = {Community Mental Health Survey 2023},
  year         = {2024},
  howpublished = {\url{https://nhssurveys.org/surveys/survey/05-community-mental-health/year/2023/}},
  note         = {NHS Patient Survey Programme. Accessed: 2026-07-28}
}
